\pdfoutput=1
\documentclass[10pt,twocolumn,letterpaper]{article}

\usepackage[pagenumbers]{cvpr}

\usepackage{cuted}      %
\usepackage{currfile}
\usepackage{caption}
\usepackage{graphicx}
\usepackage{amsmath,amssymb,amsfonts}
\usepackage{booktabs}
\usepackage{multirow}
\usepackage{makecell}
\usepackage{xspace}
\usepackage[dvipsnames]{xcolor}
\usepackage{tikz}
\usetikzlibrary{arrows.meta,positioning,calc,fit,backgrounds,decorations.pathmorphing,shapes.misc,shapes.geometric}
\usepackage{pifont}
\usepackage{bm}
\usepackage{microtype}

\newif\ifwithsupp
\withsuppfalse
\IfFileExists{withsupp.flag}{\withsupptrue}{}

\newcommand{\suppref}[2]{\ifwithsupp\ref{#1}\else #2\fi}
\newcommand{\ofsupp}{\ifwithsupp\else\ of the supplementary material\fi}

\newcommand{\method}{PD-SWM\xspace}

\newcommand{\swm}{Spiking-WM\xspace}

\newcommand{\dv}{DreamerV3\xspace}

\newcommand{\LN}{\mathrm{LN}}
\newcommand{\cmark}{\ding{51}}
\newcommand{\xmark}{\ding{55}}

\newcommand{\tabfont}{\footnotesize}
\usepackage{colortbl}
\definecolor{oursblue}{RGB}{220,238,251}
\makeatletter
\newcommand{\oursstrut}{\rule[-\dimexpr\dp\@arstrutbox+\aboverulesep\relax]{0pt}{\dimexpr\ht\@arstrutbox+\dp\@arstrutbox+\aboverulesep+\belowrulesep\relax}}
\newcommand{\ourstopstrut}{\rule{0pt}{\dimexpr\ht\@arstrutbox+\belowrulesep\relax}}
\newcommand{\oursbotstrut}{\rule[-\dimexpr\dp\@arstrutbox+\aboverulesep\relax]{0pt}{\dimexpr\dp\@arstrutbox+\aboverulesep\relax}}
\makeatother
\newcommand{\oursmidrule}{\specialrule{\lightrulewidth}{0pt}{0pt}}
\newcommand{\oursrow}{\rowcolor{oursblue}}
\newcommand{\oursfirst}[2]{\multicolumn{1}{@{}>{\columncolor{oursblue}[0pt][\tabcolsep]}#1}{\oursstrut #2}}
\newcommand{\ourslast}[1]{\multicolumn{1}{>{\columncolor{oursblue}[\tabcolsep][0pt]}c@{}}{#1}}
\newcommand{\oursabove}{\specialrule{\lightrulewidth}{\aboverulesep}{0pt}}
\newcommand{\oursbelow}{\specialrule{\lightrulewidth}{0pt}{\belowrulesep}}
\newcommand{\oursbottom}{\specialrule{\heavyrulewidth}{0pt}{\belowbottomsep}}

\withsupptrue

\definecolor{cvprblue}{rgb}{0.21,0.49,0.74}
\usepackage[pagebackref,breaklinks,colorlinks,allcolors=cvprblue]{hyperref}

\title{Spiking World Models with Persistent Dendritic Neurons}

\newcommand{\projecturl}{https://wxqnl.github.io/pdswm/}
\let\cvprendabstract\endabstract
\def\endabstract{\par\noindent Project page: \href{\projecturl}{\projecturl}\cvprendabstract}

\author{
Mingquan Liu$^{1,2}$\quad Shuai Wang$^{1}$\quad Simo Wu$^{2}$\quad Wenjie Wei$^{3}$\\
Peng Zhou$^{2,\dagger}$\quad Malu Zhang$^{1,\dagger}$\quad Yang Yang$^{1}$\\[0.4em]
{\normalsize $^{1}$University of Electronic Science and Technology of China\quad $^{2}$LuxiTech}\\
{\normalsize $^{3}$National University of Singapore}
}
\hypersetup{
  pdftitle={Spiking World Models with Persistent Dendritic Neurons},
  pdfauthor={Mingquan Liu, Shuai Wang, Simo Wu, Wenjie Wei, Peng Zhou, Malu Zhang, Yang Yang}
}

\begin{document}
\maketitle
\begingroup
\renewcommand{\thefootnote}{\fnsymbol{footnote}}
\footnotetext[2]{\raggedright Corresponding authors: {\tt maluzhang@uestc.edu.cn}, {\tt zp.pengzhou@gmail.com}.}
\endgroup

\begin{abstract}
Spiking neural network (SNN) world models approach the control performance of artificial neural network (ANN) world models, but they struggle to recall cues from the distant past.
Our analysis traces this to two core problems of existing spiking neurons.
In the evolution of the state over time, distant inputs leave traces that are too weak, and the times at which inputs occurred are hard to tell apart.
In the spike readout, resetting the state at firing overwrites the stored memory.
Inspired by the internal neural dynamics of biological dendrites, we propose \method, an SNN world model based on Persistent Dendritic Neurons (PDNs).
Persistent Dendritic Memory (PDM) stores information in damped oscillating channels with diverse retention times and frequencies, and their phases mark when inputs occurred.
A Normalized Write Gain (NWG) keeps distant traces strong enough to drive the readout.
Stateless Somatic Readout (SSR) integrates the dendritic memory with the current input at every step and fires spikes without resetting the dendrites.
On BSuite, Memory Maze and other partially observable benchmarks, \method surpasses other SNN world models in long-term memory and ANN world models in decisions that depend on long histories, while keeping its control performance.
These results show that suitable internal dynamics of spiking neurons give SNN world models long-term memory.
\end{abstract}

\section{Introduction}
\label{sec:intro}

\begin{figure}[t]
  \centering
  \includegraphics[width=\linewidth]{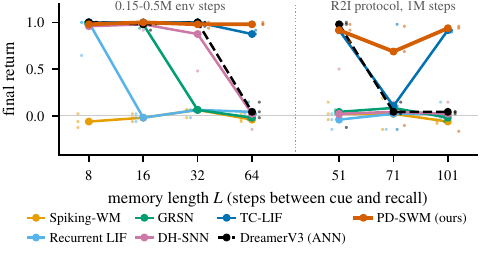}
  \caption{\textbf{SNN world models struggle to recall distant cues.}
    Final return on BSuite memory length~\cite{osband2020bsuite}, where the agent is rewarded only if it recalls a cue seen $L$ steps earlier.
    A return of 1 means always correct, and 0 is chance.
    Lines give the median of three seeds, and dots the single seeds.
    The spiking models differ only in the sequence model, and the dashed line is the ANN world model \dv.
    Budgets are 150k to 500k environment steps for $L$=8 to 64, and $L$=51, 71 and 101 follow R2I~\cite{samsami2024r2i} with 1M steps.}
  \label{fig:memlen}
\end{figure}

Model-based reinforcement learning (MBRL) uses a world model to predict the dynamics of the environment and rolls out trajectories in its latent space.
This greatly improves the sample efficiency of decision making~\cite{ha2018world,hafner2019planet}.
However, the continual state updates and the repeated predictions over many steps~\cite{hafner2020dreamer,hafner2025dreamerv3,deng2023s4wm} bring computational and energy costs.
These costs limit its use in autonomous systems with limited resources~\cite{davies2018loihi,sun2025spikingwm}.
Therefore, it is important to explore world models that combine predictive ability with efficiency.

Spiking neural networks (SNNs) communicate with discrete spikes.
Their activation is sparse and driven by events, so they can run inference with high energy efficiency on neuromorphic hardware~\cite{roy2019towards,maass1997networks,davies2018loihi,orchard2021loihi2}.
Recent work extends SNNs to reinforcement learning (RL) and world models.
These models approach the performance of world models based on artificial neural networks (ANNs) at a lower energy cost of inference~\cite{fang2021sew,zhou2023spikformer,yao2023sdt,bellec2018lsnn,yin2021adaptive,zheng2024dhsnn,zhang2024tclif,tang2020popsan,liu2023dsqn,qin2025grsn,sun2025spikingwm}.
However, the memory of existing SNN world models rests on the dynamics of their spiking neurons, and these neurons struggle to recall cues from the distant past.
As shown in \cref{fig:memlen}, on RL tasks that test memory~\cite{osband2020bsuite,morad2023popgym,pasukonis2023memorymaze}, existing spiking neurons recall cues from a few steps earlier, but the returns mostly fall to chance when the cue lies far back.
The analysis in \cref{sec:analysis} shows that this comes from two core problems of existing spiking neurons.
In the evolution of the state over time, distant inputs leave traces too weak to drive the readout~\cite{izhikevich2001resonate,higuchi2024brf,zhang2025drf}, and the times at which inputs occurred are hard to tell apart~\cite{bellec2018lsnn,yin2021adaptive,zheng2024dhsnn,zhang2024tclif,tang2020popsan,liu2023dsqn,sun2025spikingwm}.
In the spike readout, resetting the state at firing overwrites the stored memory~\cite{bellec2018lsnn,yin2021adaptive,zhang2024tclif,sun2025spikingwm}.
SNN world models therefore need neurons whose internal dynamics solve both problems, so that past information supports predictions and decisions.

The dendrites of biological neurons inspire this design.
Plateau potentials and subthreshold resonance let dendrites hold information~\cite{hutcheon2000resonance,major2013active,ulrich2002dendritic}.
In cortical pyramidal neurons, the apical dendrites persistently encode task rules inferred from past feedback, and the soma encodes the current sensory input~\cite{zhang2026dendritic}.
Following this division of labor, we propose \method, an SNN world model based on Persistent Dendritic Neurons (PDNs).
As shown in \cref{fig:overview}, its sequence model consists of PDNs, in which the dendrites store the memory and the soma fires spikes.
For the evolution of the state over time, Persistent Dendritic Memory (PDM) keeps information in damped oscillating channels across environment steps and imagined rollouts.
The decay rate of each channel sets how long it remembers, and the phase records when an input arrived.
PDM also uses a Normalized Write Gain (NWG) to keep distant traces strong enough to drive the readout.
For the spike readout, Stateless Somatic Readout (SSR) integrates the dendritic memory with the current input at every step and fires spikes without resetting the dendrites.
Firing therefore leaves the stored memory intact.

We evaluate \method extensively on several partially observable RL tasks and 3D visual maze tasks.
On BSuite memory length~\cite{osband2020bsuite}, \method acts on a cue seen 101 steps earlier, while \dv stops at 51 steps under the same training budget.
On POPGym RepeatPrevious Medium~\cite{morad2023popgym}, \method is the only method that performs far better than chance.
The experiments show that suitable internal neural dynamics let spiking neurons overcome the memory bottleneck of SNN world models.
\method thereby shows strong prediction and decision making in complex and dynamic environments.
The main contributions are as follows.
\begin{itemize}
\item We analyze why existing spiking neurons struggle to recall cues from the distant past and trace it to two core problems, the evolution of the state over time and the spike readout.
\item We propose the PDN, whose dendrites and soma solve these two problems. PDM stores information in damped oscillating channels with diverse retention times and frequencies, and NWG keeps distant traces strong, so inputs at different times leave independent traces. SSR reads the dendritic memory out as spikes at every step without resetting the dendrites.
\item We propose a paradigm for SNN world models that replaces only the neurons of the sequence model in a shared world model, and we build \method on PDNs. Experiments show that \method outperforms the compared spiking and ANN world models on decision tasks that require long-term memory and keeps its performance on standard control tasks.
\end{itemize}

\section{Related Work}
\label{sec:related}

\subsection{World models and memory}
\label{sec:related_wm}

Latent world models learn a recurrent hidden state from observations and actions.
They use this state to simulate the environment and to plan behavior~\cite{ha2018world,hafner2019planet,hafner2020dreamer,hafner2025dreamerv3,hafner2021dreamerv2}.
In partially observable tasks, this state carries the memory of the agent, and the recurrent architecture sets how long the agent remembers.
The Dreamer family keeps its recurrent state in a gated recurrent unit (GRU)~\cite{cho2014gru}, and transformer world models read a limited context of history through attention~\cite{micheli2023iris,robine2023twm,zhang2023storm}.
S4WM~\cite{deng2023s4wm} and R2I~\cite{samsami2024r2i} use linear state space recurrences and clearly outperform \dv on long-term memory tasks~\cite{osband2020bsuite,morad2023popgym,pasukonis2023memorymaze}.
Studies often evaluate memory apart from exploration and credit assignment with state probes~\cite{pasukonis2023memorymaze,wijmans2023maps} or dedicated benchmarks~\cite{ni2023transformers}.
Such linear recurrences have also been extended to long sequence modeling~\cite{orvieto2023lru,voelker2019lmu} and to memory in model-free RL~\cite{lu2023s5icrl,morad2023ffm}.
Among them, LRU~\cite{orvieto2023lru} initializes the input gain according to the decay magnitude to keep the scale of the state stable.
However, all these models are ANNs, whose units communicate with continuous values.
In SNN world models, units pass only binary spikes, so long-term memory is stored mainly in the internal states of the neurons.

\subsection{Spiking RL and neurons with long memory}
\label{sec:related_snn}

In spiking RL, most policy and value networks simulate only within a single environment step and clear their state at the end of the step~\cite{tang2020popsan,liu2023dsqn}.
Only a few recurrent architectures pass temporal information across environment steps~\cite{qin2025grsn,huebotter2025spiking}.
Among SNN world models, \swm~\cite{sun2025spikingwm} introduces multicompartment neurons, but it still resets their state at every environment step.
To extend the memory of a single spiking neuron, studies inspired by dendritic computation~\cite{london2005dendritic,poirazi2003pyramidal,larkum2013cellular,beniaguev2021single} introduce dendritic mechanisms with multiple time constants or oscillations~\cite{zheng2024dhsnn,zhang2024tclif,zhang2025drf}.
Other work adds adaptive thresholds and resonate-and-fire dynamics~\cite{bellec2018lsnn,yin2021adaptive,izhikevich2001resonate,higuchi2024brf}, parallel neurons without reset~\cite{fang2023psn}, and linear state space recurrences~\cite{shen2025spikingssm,bal2025pspikessm,fabre2025silif,stan2024learning}.
However, most of these neurons are designed for offline sequence classification.
Their state is reset with each sample and has to hold memory only within one sequence.
A world model instead runs on an unbounded stream of observations and in imagination.
It needs to know exactly how long ago each input occurred, and it has to read its internal state at every step.
Decay by a real factor and oscillation at a single frequency can hardly tell when events occurred.
States with long time constants receive the weakest writes, and the reset after each spike rewrites the state at every readout.
These neurons therefore lack three things a world model needs, namely long-term memory, a sense of time and readouts that leave the state intact.

\section{Preliminaries}
\label{sec:prelim}

\begin{figure*}[t]
  \centering
  \includegraphics[width=\textwidth]{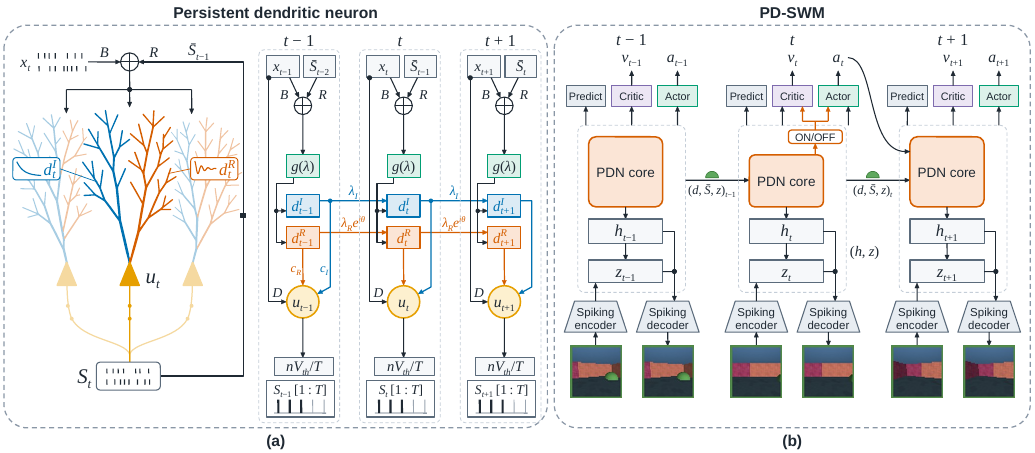}
  \caption{\textbf{\method.}
  (a) A layer of Persistent Dendritic Neurons (PDNs) and its update over three environment steps.
  Every neuron receives $x_t$ and $\bar S_{t-1}$, and the black square marks a delay of one step.
  $I$ and $R$ mark the integrator channels (blue) and the resonant channels (vermilion).
  The retention $\lambda_I,\lambda_R$, the write gain $g(\lambda)$ and the readout weights $c_I,c_R$ are channelwise.
  (b) The world model unrolled over three steps.
  The state $(d,\bar S,z)_t$ carries over to the next step, and the heads read $(h_t,z_t)$.
  The actor and the critic also read the ON/OFF spike encoding of the dendritic state.
  The frames are observations at three consecutive steps of Memory Maze evaluation trajectory 0.
  The green object leaves the view at step $t+1$, and the green icons mark that the carried state keeps it, as shown in Appendix~\suppref{supp:mm}{I}.}
  \label{fig:overview}
\end{figure*}

\subsection{Recurrent world models}
\label{sec:rssm}

We build on the recurrent state space model (RSSM)~\cite{hafner2019planet} of \dv~\cite{hafner2025dreamerv3}.
At environment step $t$, the sequence model updates the deterministic state $h_t$ from the previous state and the action $a_{t-1}$.
The encoder infers the stochastic state $z_t$ from $h_t$ and the observation $o_t$, and the dynamics predictor predicts $z_t$ from $h_t$ alone:
\begin{align}
h_t &= f_\phi(h_{t-1}, z_{t-1}, a_{t-1}), \label{eq:rssm}\\
z_t &\sim q_\phi(z_t \mid h_t, o_t), \qquad \hat z_t \sim p_\phi(\hat z_t \mid h_t), \label{eq:rssm_z}
\end{align}
where $\phi$ denotes the parameters of the world model.
The reward, continuation and decoder heads read $(h_t,z_t)$.
The sequence model is the only path from one step to the next, so $h_t$ holds the memory of the agent.
At every step it is written with $(z_{t-1},a_{t-1})$, kept until the next step, and read by the dynamics predictor, the prediction heads and the policy.
Imagined rollouts have no observations.
There, $z_t$ is sampled from the dynamics predictor, and $h_t$ advances only through the updates of the sequence model itself.

\subsection{Spiking neurons}
\label{sec:lif}

The leaky integrate-and-fire (LIF) neuron is usually discretized with the Euler method~\cite{fang2021plif}.
At simulation step $n$, it charges, fires and resets:
\begin{align}
H[n] &= V[n-1] + \frac{1}{\tau}\big(X[n] - V[n-1]\big), \label{eq:lif}\\
S[n] &= \Theta\big(H[n] - V_{\mathrm{th}}\big), \quad V[n] = H[n]\big(1 - S[n]\big), \label{eq:lif_fire}
\end{align}
where $X[n]$ is the input current, $H[n]$ and $V[n]$ are the membrane potentials before firing and after the reset, $\tau>1$ is the membrane time constant in simulation steps, $V_{\mathrm{th}}$ is the threshold, and the reset potential is 0.
An SNN world model simulates its neurons for $T$ steps per environment step.

\section{Method}
\label{sec:method}

As shown in \cref{fig:overview}, we propose the Persistent Dendritic Neuron (PDN).
Its dendrites keep the memory of the world model, and its soma reads the memory out as spikes.
\Cref{sec:analysis} analyzes why existing spiking neurons struggle to recall cues from the distant past and attributes it to two core problems, the evolution of the state over time and the spike readout.
Persistent Dendritic Memory (PDM) and Stateless Somatic Readout (SSR) in \cref{sec:pdn} solve these two problems in turn.
Each of their designs pairs one cause found by the analysis with one property of persistent cortical dendrites, and \cref{sec:ablation} shows that all of them are necessary.
\Cref{sec:paradigm} proposes a paradigm for SNN world models and forms the sequence model of \method from PDNs.

\subsection{Recalling distant cues}
\label{sec:analysis}

As shown in \cref{fig:memlen}, world models struggle to recall cues from the distant past when the sequence model uses existing spiking neurons.
Information passes from one step to the next only through the sequence model, and neurons pass only binary spikes to each other.
The cue is therefore stored mainly in the internal states of the neurons.
For the LIF neuron of \cref{eq:lif,eq:lif_fire}, the trace that an input $j$ simulation steps back leaves in the membrane potential is
\begin{equation}
\frac{\partial H[n]}{\partial X[n-j]} = \Big(1-\frac{1}{\tau}\Big)^{j}\cdot\frac{1}{\tau}\cdot\prod_{i=1}^{j}\big(1-S[n-i]\big).
\label{eq:influence}
\end{equation}
To recall a distant cue, the trace must still drive the readout when $j$ is large, it must mark the time, and it must not change when the neuron fires.
The first two requirements depend on leaking and integration, and the third depends on firing.
The problem therefore reduces to two core problems, the evolution of the state over time and the spike readout.

The evolution of the state over time limits both the strength of the trace and its timing.
If the neuron is cleared at the start of each environment step, the cue does not reach the next step.
If the state is kept across steps and the neuron does not fire, the trace is $(1-1/\tau)^j/\tau$.
Keeping it for $j$ steps requires $\tau\gtrsim j$, which makes the write gain $1/\tau$ small.
For any $\tau>1$,
\begin{equation}
\frac{1}{\tau}\Big(1-\frac{1}{\tau}\Big)^{j} < \frac{1}{e\,j},
\label{eq:bound}
\end{equation}
so the more distant the cue, the weaker its trace, and the trace can hardly drive the readout.
A real trace also has only a magnitude, so an early strong input and a recent weak input can leave the same trace.
When $\tau\gtrsim j$, the ratio $1-1/\tau$ between the traces of two adjacent steps is close to 1.
Multiple time constants~\cite{bellec2018lsnn,yin2021adaptive,zheng2024dhsnn} share this problem, so the readout cannot tell at which step the cue appeared.
Oscillation marks time by the phase $j\theta$~\cite{zhang2024tclif,izhikevich2001resonate}, but a single frequency cannot separate intervals that differ by a whole number of periods $2\pi/\theta$.

The spike readout fails because the membrane potential both stores the memory and fires.
The world model reads $h_t$, which consists of spikes, at every step, so the neurons that hold the cue must fire.
A hard reset, however, sets the third factor of \cref{eq:influence} to 0 after the first spike.
A soft reset $V[n]=H[n]-V_{\mathrm{th}}S[n]$~\cite{bellec2018lsnn,yin2021adaptive,zhang2024tclif} expands to
\begin{equation}
V[n] = \sum_{j\ge0}\Big(1-\frac{1}{\tau}\Big)^{j}\Big(\frac{1}{\tau}X[n-j]-V_{\mathrm{th}}S[n-j]\Big).
\label{eq:softreset}
\end{equation}
The membrane potential is then the trace of the inputs minus the trace of the spikes, so the memory changes with the number of readouts.
Multicompartment neurons also reset their dendrites when they fire~\cite{sun2025spikingwm}.
In summary, these two core problems are why existing spiking neurons struggle to recall cues from the distant past.

\subsection{Persistent Dendritic Neurons}
\label{sec:pdn}

A PDN layer has $N$ neurons, each with $M$ dendritic channels, and is updated once per environment step.
At environment step $t$, the firing rates $x_t$ of the input spikes over the $T$ simulation steps and $\bar S_{t-1}$ of the layer at the previous step are written into the dendrites through synapses,
\begin{equation}
I_t = B x_t + R\,\bar S_{t-1},
\label{eq:layer}
\end{equation}
where $B$ and $R$ are synaptic matrices.
For the evolution of the state over time, Persistent Dendritic Memory (PDM) models the subthreshold resonance of apical dendrites~\cite{hutcheon2000resonance,ulrich2002dendritic} in simplified form with damped oscillators.
Each dendritic channel follows the linear subthreshold dynamics of a resonate-and-fire neuron~\cite{izhikevich2001resonate},
\begin{equation}
d_t = \lambda e^{i\theta} d_{t-1} + g(\lambda)\, I_t, \qquad \lambda = e^{-1/\tau},
\label{eq:pdm}
\end{equation}
where $d_t\in\mathbb{C}^{NM}$ is the dendritic state, all operations are elementwise, and $g(\lambda)$ is the write gain.
The retention time $\tau$ of each channel is counted in environment steps and initialized between 1 and 1000.
It is learned together with the phase increment $\theta$ of each resonant channel, and $\theta$ is fixed to 0 for the integrator channels.
An input from $k$ steps back leaves the trace $g(\lambda)\lambda^k e^{ik\theta}I_{t-k}$.
Its magnitude $\lambda^k$ sets how long it is kept, and its phase $k\theta$ marks how long ago it occurred, so $\tau$ and $\theta$ control retention and timing separately.
Combined, the phases at different frequencies separate intervals that differ by a whole number of periods of a single frequency.
The dendritic state keeps evolving across environment steps and during imagined rollouts, and firing does not reset it.

PDM also keeps distant traces strong with a Normalized Write Gain (NWG).
Plateau potentials in dendrites last long and remain strong enough to make the soma fire~\cite{major2013active}, and NWG gives the dendritic channels the same property.
By \cref{eq:pdm}, the impulse response $g(\lambda)\lambda^k e^{ik\theta}$ has the energy
\begin{equation}
\sum_{k=0}^{\infty}\big|g(\lambda)\lambda^k e^{ik\theta}\big|^2 = \frac{g(\lambda)^2}{1-\lambda^2}.
\label{eq:energy}
\end{equation}
With the leaky integration write $g(\lambda)=1-\lambda$, the energy is $(1-\lambda)/(1+\lambda)\approx1/(2\tau)$, so channels with longer retention are weaker, as in \cref{eq:bound}.
NWG sets the energy of every channel to 1, which gives
\begin{equation}
g(\lambda) = \sqrt{1-\lambda^2}.
\label{eq:nwg}
\end{equation}
A channel with $\tau\approx2k$ then keeps a trace of about $1/\sqrt{ek}$ after $k$ steps, which is $\sqrt{ek}$ times the bound of \cref{eq:bound} at $j=k$.
A trace far below the threshold barely changes the firing, so in spiking neurons the write gain sets how far back the neuron can recall.
LRU~\cite{orvieto2023lru} uses the same factor in ANNs to keep the scale of the state stable at initialization.
PDM computes $g(\lambda)$ from the learned $\lambda$ throughout training, so every channel keeps unit energy however large $\tau$ becomes.
At inference, $g(\lambda)$ is a constant and adds no operations, as detailed in Appendix~\suppref{supp:pdn}{B}\ofsupp.

\begin{figure}[t]
  \centering
  \includegraphics[width=\linewidth]{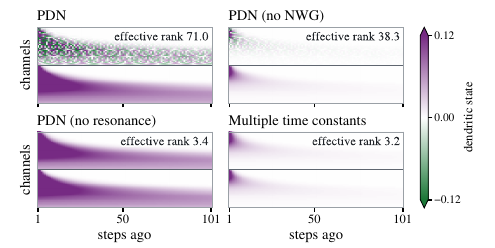}
  \caption{\textbf{Inputs at different times leave independent traces in the dendrites.}
    Column $k$ of each panel is the dendritic state left by a unit input $k$ steps earlier, with $\tau$ and $\theta$ from the agent for BSuite memory length 101.
    Rows show the real parts of 64 of the 1024 channels, the resonant channels of PDN above the line and integrator channels below, sorted by retention time.
    PDN (no resonance) sets all $\theta$ to 0, and PDN (no NWG) uses the write gain $1-\lambda$.
    Both changes give multiple time constants as in \cref{sec:analysis}.}
  \label{fig:effrank}
\end{figure}

As shown in \cref{fig:effrank}, PDM leaves a different pattern across the channels for every past step, and the pattern remains visible 101 steps later.
Without the resonance, all steps leave nearly the same pattern at different strengths, and without NWG, distant patterns fade.
The effective rank~\cite{roy2007erank} measures how many of these traces are independent, and Appendix~\suppref{supp:pdn}{B} gives the computation.
For inputs 1 to 101 steps back, it is 71.0 with PDM, 3.4 without the resonance and 38.3 without NWG.
PDM thus keeps distant cues across steps, strong enough to drive the readout and marked with the time they appeared.
This solves the problem of the evolution of the state over time.

For the spike readout, Stateless Somatic Readout (SSR) separates memory from firing.
The dendrites keep the memory, and the soma only fires.
At every environment step, the soma integrates the dendrites with the feedforward input and fires over the $T$ simulation steps with $T$ increasing thresholds,
\begin{align}
u_t &= \textstyle\sum_{m=1}^{M}\mathrm{Re}\big(c_m \odot d_{t,m}\big) + D x_t, \label{eq:soma}\\
S_t[n] &= \Theta\big(u_t - nV_{\mathrm{th}}/T\big), \qquad n=1,\dots,T, \label{eq:soma_fire}
\end{align}
where $d_{t,m}\in\mathbb{C}^{N}$ is the $m$th channel of every neuron, $c_m\in\mathbb{C}^{N}$ are readout weights, and $D$ is a synaptic matrix.
The spike count encodes $u_t$ in $T+1$ levels.
The soma has no state to reset, and the dendrites are not reset by firing.
The trace of an input $k$ steps back in the dendrites therefore stays $g(\lambda)\lambda^k e^{ik\theta}I_{t-k}$.
This is as if the third factor of \cref{eq:influence} were always 1, and no $V_{\mathrm{th}}$ is subtracted at each spike as in \cref{eq:softreset}.
The spikes return to the dendrites only at the next environment step, as input current through the learned synapses $R$.
Like $x_t$, they are an input, and neurons still pass only binary spikes to each other.
SSR therefore lets the neuron read out its memory as spikes at every step without changing it.
This solves the problem of the spike readout.

\subsection{\method}
\label{sec:paradigm}

\Cref{sec:analysis} shows that the memory of an SNN world model depends on the neurons of its sequence model.
We therefore propose a paradigm for SNN world models.
The paradigm keeps the RSSM of \cref{eq:rssm,eq:rssm_z}, and all its networks are SNNs.
The modules outside the sequence model consist of LIF layers, and the neuron of the sequence model is a replaceable core $\mathcal{N}$,
\begin{align}
s^{\ell}[n] &= \mathrm{LIF}\big(W^{\ell}s^{\ell-1}[n]\big), \qquad n=1,\dots,T, \label{eq:liflayer}\\
(h_t,\xi_t) &= f_\phi^{\mathcal{N}}(h_{t-1},\xi_{t-1},z_{t-1},a_{t-1}), \label{eq:core}
\end{align}
where $s^{\ell}[n]$ is the spike output of layer $\ell$ at simulation step $n$ and $W^{\ell}$ is a linear map.
The LIF neurons follow \cref{eq:lif,eq:lif_fire}, and their membrane potentials are cleared at the start of every environment step.
Each module takes the mean firing rate over the $T$ simulation steps and outputs distribution parameters through a linear map.
Here, $\xi_t$ is the internal state the core passes to the next step, and $h_t$ holds the spikes of the $N$ neurons of the sequence model over the $T$ simulation steps.
Choosing $\mathcal{N}$ gives an SNN world model.

\method takes $\mathcal{N}$ to be the PDN with $\xi_t=(d_t,\bar S_t)$, and its sequence model consists of PDM and SSR.
The sequence model, the encoder, the dynamics predictor, the prediction heads and the policy are
\begin{align}
d_t &= \mathrm{PDM}\big(d_{t-1},\,Bx_t+R\,\bar S_{t-1}\big), \label{eq:pdswm_pdm}\\
h_t &= \mathrm{SSR}\big(d_t,\,x_t\big), \label{eq:pdswm_ssr}\\
z_t &\sim q_\phi(z_t\mid h_t,o_t), \qquad \hat z_t\sim p_\phi(\hat z_t\mid h_t), \label{eq:pdswm_z}\\
\hat y_t &\sim p_\phi(\hat y_t\mid h_t,z_t), \qquad a_t\sim\pi_\psi(a_t\mid h_t,z_t,\tilde d_t), \label{eq:pdswm_policy}
\end{align}
where PDM updates the dendrites with the input current of \cref{eq:layer} by \cref{eq:pdm,eq:nwg}, and SSR fires by \cref{eq:soma,eq:soma_fire}.
The input layer of \cref{eq:liflayer} encodes $(z_{t-1},a_{t-1})$ as spikes, and $x_t$ is their firing rate over the $T$ simulation steps.
The variable $\hat y_t$ stands for the reward, the continuation flag and the observation.
The policy and value networks also read the ON/OFF spike encoding $\tilde d_t$ of the dendritic state, which carries finer timing information than the $T+1$ spike count levels of $h_t$.
Appendix~\suppref{supp:pdn}{B} describes the encoding.
\method thus keeps distant cues across steps with PDM and reads them out as $h_t$ at every step with SSR.
Both world model predictions and policy decisions can use these cues.

\section{Experiments}
\label{sec:experiments}

\begin{table*}[t]
  \centering\tabfont
  \caption{\textbf{Benchmark results.}
  On BSuite memory length~\cite{osband2020bsuite}, \cmark\ means that the evaluation return reaches 0.9 within the budget, the criterion of R2I~\cite{samsami2024r2i}, in at least two of three seeds, and for R2I in the median of its 10 runs.
  Lengths marked $^\dagger$ use the lengths and budget of R2I, and -- means not reported.
  RepeatPrevious~\cite{morad2023popgym} reports the mean return of the final agent over 512 episodes, and chance is $-0.5$.
  On Memory Maze~\cite{pasukonis2023memorymaze}, a constant predictor reaches an object MSE of 24.0 and a wall accuracy of 80.8\%.
  Appendices~\suppref{supp:setup}{C} and~\suppref{supp:mm}{I} give the details.}
  \label{tab:rl}
  \setlength{\tabcolsep}{4.8936pt}
\begin{tabular}{@{}l ccccccc cc cc cc@{}}
\toprule
 & \multicolumn{7}{c}{BSuite memory length} & \multicolumn{2}{c}{RepeatPrevious $\uparrow$} & \multicolumn{2}{c}{Memory Maze 9$\times$9} & \multicolumn{2}{c}{Walker walk $\uparrow$} \\
\cmidrule(lr){2-8}\cmidrule(lr){9-10}\cmidrule(lr){11-12}\cmidrule(l){13-14}
Method & $L$=8 & 16 & 32 & 64 & 51$^\dagger$ & 71$^\dagger$ & 101$^\dagger$ & Easy & Medium & Object MSE $\downarrow$ & Walls \% $\uparrow$ & Proprio. & Pixels \\
Budget (env.\ steps) & 150k & 200k & 300k & 500k & 1M & 1M & 1M & 2M & 2M & \multicolumn{2}{c}{1M updates} & 500k & 1M frames \\
\midrule
\dv (ANN)~\cite{hafner2025dreamerv3} & \cmark & \cmark & \cmark & \xmark & \cmark & \xmark & \xmark & 0.38 & $-$0.43 & 9.8 & 85.3 & \textbf{953} & \textbf{968} \\
R2I (ANN)~\cite{samsami2024r2i} & -- & -- & -- & -- & \cmark & \cmark & \xmark & $-$0.51 & $-$0.50 & \textbf{3.6} & \textbf{85.8} & 916 & 858 \\
\midrule
\swm~\cite{sun2025spikingwm} & \xmark & \xmark & \xmark & \xmark & \xmark & \xmark & \xmark & 0.44 & $-$0.50 & 11.8 & 83.5 & 923 & 917 \\
Recurrent LIF & \cmark & \xmark & \xmark & \xmark & \xmark & \xmark & \xmark & \textbf{0.68} & $-$0.51 & 11.7 & 83.7 & 807 & 943 \\
GRSN~\cite{qin2025grsn} & \cmark & \cmark & \xmark & \xmark & \xmark & \xmark & \xmark & 0.31 & $-$0.50 & 11.5 & 83.3 & 863 & 803 \\
DH-SNN~\cite{zheng2024dhsnn} & \cmark & \cmark & \cmark & \xmark & \xmark & \xmark & \xmark & $-$0.43 & $-$0.49 & 11.9 & 83.3 & 917 & 860 \\
TC-LIF~\cite{zhang2024tclif} & \cmark & \cmark & \cmark & \cmark & \cmark & \xmark & \cmark & 0.01 & $-$0.50 & 12.3 & 82.7 & 807 & 589 \\
\oursabove
\oursrow \oursfirst{l}{\textbf{\method (ours)}} & \cmark & \cmark & \cmark & \cmark & \cmark & \cmark & \cmark & \textbf{0.68} & \textbf{0.45} & 9.0 & 83.8 & 923 & \ourslast{929} \\
\oursbottom
\end{tabular}

\end{table*}

\subsection{Setup}
\label{sec:setup}

\paragraph{Models.}
The spiking models share one world model of the size of DreamerV3-S and differ only in the sequence model.
The spiking baselines are \swm~\cite{sun2025spikingwm} with its sequence model of multicompartment neurons, recurrent LIF neurons as commonly used in spiking RL, and the spiking neurons with long memory GRSN~\cite{qin2025grsn}, DH-SNN~\cite{zheng2024dhsnn} and TC-LIF~\cite{zhang2024tclif}.
\dv~\cite{hafner2025dreamerv3} uses the same architecture with a GRU core and no spikes.
R2I~\cite{samsami2024r2i} is an ANN world model designed for memory tasks.
We run its official code on POPGym, Memory Maze and walker walk, and cite its published results on BSuite.
Within a benchmark, the other models use the same hyperparameters, training budget and evaluation.
Appendices~\suppref{supp:mcn}{A}, \suppref{supp:pdn}{B} and \suppref{supp:setup}{C} give the implementations and parameter counts, and Appendix~\suppref{supp:energy}{J} gives the operation counts and energy estimates.

\paragraph{Benchmarks.}
We use benchmarks with public protocols and ANN results.
BSuite memory length~\cite{osband2020bsuite} shows a cue and, after $L$ uninformative steps, rewards the action that recalls the cue.
We use $L$ = 8, 16, 32 and 64, and the lengths 51, 71 and 101 used by R2I.
POPGym RepeatPrevious~\cite{morad2023popgym} rewards the agent at every step for naming the suit of the card shown $k$ steps earlier, with $k=4$ for Easy and $k=32$ for Medium.
Memory Maze 9$\times$9~\cite{pasukonis2023memorymaze} is a first-person 3D maze.
Its offline probes decode the positions of the target objects and the maze layout from the state of the world model.
Walker walk from DMC~\cite{tassa2018dmc} serves as a control task without a memory demand.
Appendices~\suppref{supp:setup}{C} and \suppref{supp:reward}{D} give the budgets, training windows and reward heads.

\paragraph{World model probes.}
The return in RL also depends on exploration and credit assignment.
To measure memory alone, we train world models on data from a random policy.
Memory is measured by the AUC of reward predictions that depend on the past, where 0.5 means no memory.
Cue recall asks for the cue $L$ steps back.
RepeatPrevious asks whether the action names the card from $k$ steps back.
RepeatPrevious Hard, with $k=64$, is held out as a test.

\subsection{Memory in reinforcement learning}
\label{sec:rl}

As shown in \cref{fig:memlen} and \cref{tab:rl}, how far an SNN world model remembers depends on how its neurons keep their state.
\swm and recurrent LIF clear their state at every environment step and remember at most 8 steps.
GRSN and DH-SNN keep their state across steps, but the state decays through leaking, and GRSN stops at 16 steps and DH-SNN at 32 steps.
The compartments of TC-LIF do not decay, and it is the only baseline that learns 101 steps.
\method is the only model that succeeds at every length.
Among the ANN world models, \dv stops at 51 steps, and R2I reaches a median return of 0.32 at 101 steps~\cite{samsami2024r2i}.
At 16, 51, 64 and 71 steps, \method learns faster than TC-LIF, and at the other lengths as fast, as listed in Appendix~\suppref{supp:setup}{C}.

\begin{figure}[t]
  \centering
  \includegraphics[width=\linewidth]{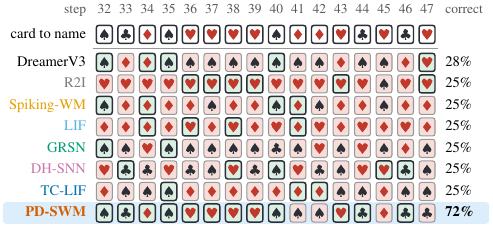}
  \caption{\textbf{Recall in RepeatPrevious Medium.}
  Each column is one step of an evaluation episode.
  The top row is the card to name, shown 32 steps earlier.
  The rows below are the cards that the final agents name, in green when correct and in red when wrong.
  The last column gives the fraction of correct answers over 512 episodes.}
  \label{fig:rp_recall}
\end{figure}

\begin{figure*}[t]
  \centering
  \includegraphics[width=\textwidth]{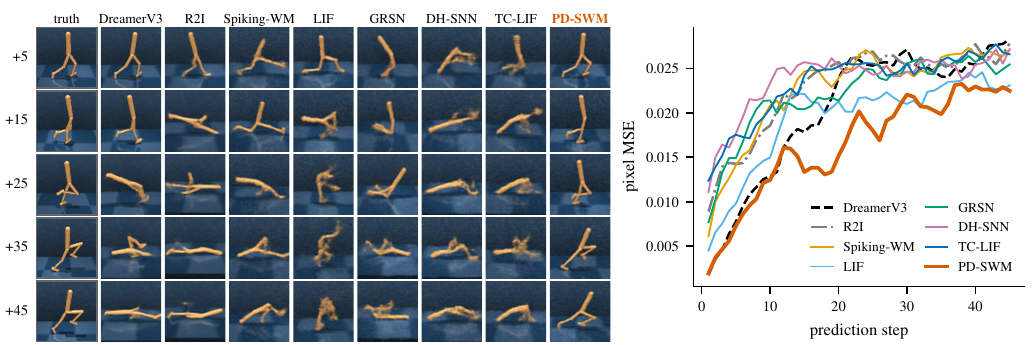}
  \caption{\textbf{Open-loop prediction on walker walk from pixels.}
  Each world model observes 5 frames and then predicts 45 frames from the actions alone.
  The right panel gives the pixel MSE averaged over 8 segments, and Appendix~\suppref{supp:diag}{H} gives the setup.}
  \label{fig:walker}
\end{figure*}

On RepeatPrevious Medium, which asks for the card from exactly 32 steps earlier, \method is the only model clearly above chance within 2M steps.
As shown in \cref{fig:rp_recall}, 72\% of its actions name the card from 32 steps earlier, and the other models stay close to the chance level of 25\%.
R2I also stays at chance, and in its paper it leaves chance only after about 3M steps~\cite{samsami2024r2i}.
When the policy reads only $(z_t,h_t)$, \method still learns 101 steps on BSuite.
Its return on Medium is then 0.22, above all baselines, as shown in Appendix~\suppref{supp:policy}{G}.
The advantage therefore comes from the state of the world model.
PDN keeps the state in dendrites that persist across environment steps.
This lets \method surpass all baselines in decisions that depend on a long history.

\subsection{Visual spatial memory and control}
\label{sec:mm}

In Memory Maze~\cite{pasukonis2023memorymaze}, once a target object leaves the view, the world model has to locate it from the history kept in the deterministic path.
As shown in \cref{tab:rl}, \method locates the target objects more accurately than the spiking baselines and \dv.
On the maze layout, the wall accuracy of every model stays close to that of the constant predictor.
A memoryless probe reads only the current image.
The error reduction of the state probe relative to it measures the history held in the state.
The spiking baselines reduce the error by at most 0.5, so their states hold almost only the current view.
\method reduces it by 2.9, more than the 2.0 of \dv, and R2I reduces it by 8.2, as detailed in Appendix~\suppref{supp:mm}{I}.
As shown in Fig.~\suppref{fig:mmaze}{I1}, after an object leaves the view, the error of the spiking baselines rises within a few steps.
\method keeps the position of the object longer than the spiking baselines and \dv.
\method thus extends the memory of SNN world models from symbolic cues to spatial memory in first-person vision.

The policy learns in imagination, so the world model also has to keep predicting without new observations.
As shown in \cref{fig:walker}, when the world models predict 45 frames from the actions alone, \method has the lowest mean error of all models, including the ANN world models \dv and R2I.
Its walker walk returns from proprioception and from pixels are close to those of \dv, the best model on this task, as shown in \cref{tab:rl}.
The dendritic memory of \method thus also supports motion prediction and control in a task without a memory demand.

\subsection{Verifying the analysis of recalling distant cues}
\label{sec:verify}

\begin{table}[t]
  \centering\tabfont
  \caption{\textbf{World model probes.}
  AUC of the reward prediction, where 0.5 means no memory.
  $^\ast$Held out as a test.
  Appendix~\suppref{supp:probe}{E} gives the protocol and the updates needed to reach 0.9.}
  \label{tab:probe}
  \setlength{\tabcolsep}{2.4pt}
\begin{tabular}{@{}l cccc ccc@{}}
\toprule
 & \multicolumn{4}{c}{Cue recall} & \multicolumn{3}{c}{RepeatPrevious} \\
\cmidrule(lr){2-5}\cmidrule(l){6-8}
Method & $L$=8 & 16 & 32 & 64 & $k$=4 & 32 & 64$^\ast$ \\
\midrule
\dv (ANN)~\cite{hafner2025dreamerv3} & \textbf{1.00} & \textbf{1.00} & \textbf{1.00} & 0.50 & 0.95 & 0.50 & 0.50 \\
\midrule
\swm~\cite{sun2025spikingwm} & 0.49 & 0.54 & 0.66 & 0.52 & 0.97 & 0.50 & 0.50 \\
Recurrent LIF & \textbf{1.00} & 0.52 & 0.50 & 0.50 & \textbf{0.99} & 0.50 & 0.50 \\
GRSN~\cite{qin2025grsn} & \textbf{1.00} & \textbf{1.00} & 0.51 & 0.51 & 0.89 & 0.51 & 0.50 \\
DH-SNN~\cite{zheng2024dhsnn} & \textbf{1.00} & \textbf{1.00} & \textbf{1.00} & 0.52 & 0.63 & 0.50 & 0.50 \\
TC-LIF~\cite{zhang2024tclif} & \textbf{1.00} & \textbf{1.00} & \textbf{1.00} & \textbf{1.00} & 0.86 & 0.50 & 0.57 \\
\oursabove
\oursrow \oursfirst{l}{\textbf{\method (ours)}} & \textbf{1.00} & \textbf{1.00} & \textbf{1.00} & \textbf{1.00} & 0.98 & \textbf{0.92} & \ourslast{\textbf{0.94}} \\
\oursbottom
\end{tabular}

\end{table}

As shown in \cref{tab:probe}, once exploration and credit assignment are removed, every model recalls a cue at least as far back as it does in RL.
The world model thus sets the upper limit of the agent's memory.
On this probe, weak distant traces and the reset at firing directly limit the memory of existing neurons.
When we let multicompartment neurons keep their state across environment steps, the cue stays in the membrane potential.
It is only about 1\% of the threshold, however, and cannot drive firing.
Only after the write gain is normalized do they learn 32 steps.
Removing the dendritic reset nearly halves the updates needed to learn 16 steps, but 64 steps fail as long as the soma resets at firing.
Appendix~\suppref{supp:interv}{F} gives the implementation and the results of these interventions.

To repeat the card from exactly $k$ steps earlier, the world model needs to remember how long ago each card appeared.
DH-SNN and TC-LIF both recall a cue from 32 steps back, yet both fail at $k=32$, as shown in \cref{tab:probe}.
The trace of the former decays by real factors with several time constants.
The compartments of the latter oscillate with one period of about 12 steps shared across the layer.
Neither can tell when an input occurred.
\method is the only model that learns $k=32$ and the held-out $k=64$.
It learns both in 8k updates, so doubling the interval adds no updates.
Its resonant channels record time at their own frequencies, as shown by the ablation in \cref{tab:ablation}.

\begin{figure}[t]
  \centering
  \includegraphics[width=\linewidth]{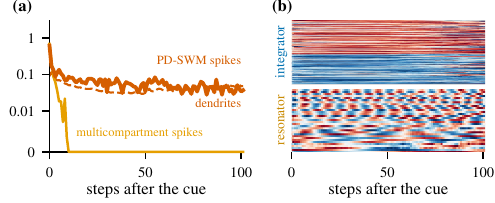}
  \caption{\textbf{Where the cue is kept.}
  The world models of the BSuite memory length 101 agents of \cref{tab:rl} read two episodes that differ only in the cue.
  (a) Difference in spikes and dendritic states between the two episodes, relative to their mean magnitude.
  (b) Difference in each dendritic channel of \method with a retention time above 100 steps, scaled by its maximum, with red and blue for the sign.}
  \label{fig:dendrites}
\end{figure}

In \cref{fig:dendrites}, the spikes of multicompartment neurons stop distinguishing two episodes that differ only in the cue after about 10 steps.
The dendrites of \method keep this difference until step 101 and pass it on to the spikes of the soma.
Integrator channels hold the cue with a fixed sign, and the phase of resonant channels rotates with the elapsed time.
In summary, the experiments confirm that the evolution of the state over time and the spike readout make existing SNN world models struggle to recall distant cues, as analyzed in \cref{sec:analysis}.
PDN keeps the memory in dendrites that persist across steps, so \method remembers both what happened and how long ago.
The deterministic path of an SNN world model can thus carry long-term memory reliably.

\subsection{Ablations}
\label{sec:ablation}

\begin{table}[t]
  \centering\tabfont
  \caption{\textbf{Ablation of the three designs.}
  The world model probes follow \cref{tab:probe}.
  \cmark\ means that the design is kept.
  PDM is split into two parts, keeping the dendritic state across environment steps and the resonant channels.
  Appendix~\suppref{supp:probe}{E} ablates the retention time.}
  \label{tab:ablation}
  \setlength{\tabcolsep}{3pt}
\begin{tabular}{@{}cccc ccc@{}}
\toprule
 & & & & \multicolumn{2}{c}{Cue recall} & RepeatPrevious \\
\cmidrule(lr){5-6}\cmidrule(l){7-7}
\makecell{PDM\\across steps} & \makecell{PDM\\resonant} & NWG & SSR & $L$=32 & 64 & $k$=32 \\
\midrule
\xmark & \cmark & \cmark & \cmark & 0.51 & 0.50 & 0.50 \\
\cmark & \xmark & \cmark & \cmark & \textbf{1.00} & \textbf{1.00} & 0.57 \\
\cmark & \cmark & \xmark & \cmark & \textbf{1.00} & 0.52 & 0.76 \\
\cmark & \cmark & \cmark & \xmark & \textbf{1.00} & 0.52 & 0.77 \\
\oursabove
\oursrow \oursfirst{c}{\cmark} & \cmark & \cmark & \cmark & \textbf{1.00} & \textbf{1.00} & \ourslast{\textbf{0.92}} \\
\oursbottom
\end{tabular}

\end{table}

As shown in \cref{tab:ablation}, PDM and NWG solve the problem of the evolution of the state over time.
When the dendrites are cleared at every environment step, no history survives across steps, and all probes fall back to chance.
Without resonant channels, the cue is still recalled, but $k=32$ fails because the time of an input can no longer be told apart.
With the leaky integration gain $1-\lambda$, channels with long retention are written too weakly, and 64 steps fail.
SSR solves the problem of the spike readout.
When the soma keeps a membrane potential and resets on firing, the readout depends on earlier spikes, and 64 steps fail as well.
PDM, NWG and SSR are therefore all necessary.
Together they let spiking neurons carry the state of a world model persistently.

\begin{table}[t]
  \centering\tabfont
  \caption{\textbf{Size control.}
  The RepeatPrevious probe at $k=32$, with the setup of \cref{tab:probe}.
  The baselines widen $h_t$ from 512 to 1024 dimensions, and \method keeps 512.}
  \label{tab:size}
  \setlength{\tabcolsep}{4pt}
\begin{tabular}{@{}l c c c@{}}
\toprule
Method & $h_t$ & \makecell{World model\\params} & AUC \\
\midrule
\dv (ANN)~\cite{hafner2025dreamerv3} & 512\,$\to$\,1024 & 7.4M\,$\to$\,11.8M & 0.50\,$\to$\,0.50 \\
\midrule
\swm~\cite{sun2025spikingwm} & 512\,$\to$\,1024 & 7.1M\,$\to$\,10.8M & 0.50\,$\to$\,0.50 \\
Recurrent LIF & 512\,$\to$\,1024 & 6.3M\,$\to$\,8.7M & 0.50\,$\to$\,0.50 \\
GRSN~\cite{qin2025grsn} & 512\,$\to$\,1024 & 6.3M\,$\to$\,8.2M & 0.51\,$\to$\,0.51 \\
DH-SNN~\cite{zheng2024dhsnn} & 512\,$\to$\,1024 & 6.3M\,$\to$\,8.7M & 0.50\,$\to$\,0.50 \\
TC-LIF~\cite{zhang2024tclif} & 512\,$\to$\,1024 & 6.3M\,$\to$\,8.7M & 0.50\,$\to$\,0.50 \\
\oursabove
\oursrow \oursfirst{l}{\textbf{\method (ours)}} & 512 & 8.4M & \ourslast{\textbf{0.92}} \\
\oursbottom
\end{tabular}

\end{table}

The ability to learn $k=32$ comes from the designs above and does not depend on a larger model.
As shown in \cref{tab:size}, when the six baselines widen $h_t$ to 1024 dimensions, their world models match or exceed that of \method in size, and their AUC at $k=32$ stays at chance.
Removing the spike feedback $R$ shrinks the world model of \method to 7.4M, the size of \dv, as listed in Appendix~\suppref{supp:setup}{C}.
The AUCs of this model on the three probes of \cref{tab:ablation} are 1.00, 1.00 and 0.94, and those of \dv are 1.00, 0.50 and 0.50.

\section{Conclusion}
\label{sec:conclusion}

We propose \method, an SNN world model based on Persistent Dendritic Neurons (PDNs).
A world model needs to recall cues from the distant past, but existing SNN world models struggle to do so.
Our analysis attributes this to two core problems of existing spiking neurons, in the evolution of the state over time and in the spike readout.
Inspired by the division of labor between dendrites and soma in pyramidal neurons, the dendrites of a PDN keep the memory across environment steps with damped oscillations of diverse retention times and frequencies.
The soma keeps no state and reads the memory out as spikes at every step, and firing does not overwrite the stored memory.
Experiments show that \method acts on a cue from 101 steps earlier.
It is the only compared model that retrieves the observation from exactly 32 steps earlier, and it outperforms ANN world models on both kinds of tasks.
We show that \method solves the difficulty of SNN world models in recalling cues from the distant past.
SNN world models can thus predict and decide from long-term memory in partially observable environments.

{
    \small
    \bibliographystyle{ieeenat_fullname}
    \bibliography{refs}
}

\clearpage
\setcounter{section}{0}
\renewcommand{\thesection}{\Alph{section}}
\renewcommand{\theHsection}{supp.\Alph{section}}  %
\counterwithin{equation}{section}
\counterwithin{table}{section}
\counterwithin{figure}{section}
\renewcommand{\theequation}{\thesection\arabic{equation}}
\renewcommand{\thetable}{\thesection\arabic{table}}
\renewcommand{\thefigure}{\thesection\arabic{figure}}
\maketitlesupplementary

\section{Updates of the baseline neurons}
\label{supp:mcn}

\paragraph{Multicompartment neuron.}
The multicompartment neuron~\cite{sun2025spikingwm} follows its official code.
The superscripts b, a and s mark its basal dendrite, apical dendrite and soma.
At each simulation step, the two dendrites update first, and the soma then integrates them:
\begin{align}
H^{c}[n] &= V^{c}[n-1] + \frac{1}{\tau_c}\big(X^{c}[n] - V^{c}[n-1]\big), \label{eq:supp_dendrite}\\
H^{\mathrm{s}}[n] &= V^{\mathrm{s}}[n-1] + \frac{\sigma(H^{\mathrm{a}}[n])}{\tau_{\mathrm{s}}}\big(H^{\mathrm{b}}[n] \nonumber\\
&\quad + X^{\mathrm{s}}[n] - 2V^{\mathrm{s}}[n-1]\big), \label{eq:supp_soma}\\
S[n] &= \Theta\big(H^{\mathrm{s}}[n] - V_{\mathrm{th}}\big), \label{eq:supp_spike}\\
V^{c}[n] &= H^{c}[n]\big(1 - S[n]\big), \label{eq:supp_reset}
\end{align}
where $c\in\{\mathrm{b},\mathrm{a}\}$ in \cref{eq:supp_dendrite} and $c\in\{\mathrm{b},\mathrm{a},\mathrm{s}\}$ in \cref{eq:supp_reset}.
The function $\sigma$ is the sigmoid.
The dendrites read two inputs.
One is the input spikes $x[n]$ of the sequence model at simulation step $n$.
The other is the spikes $S_{t-1}[n]$ of the same layer at the same simulation step of the previous environment step.
The soma reads only $x[n]$.
Thus $X^{c}[n]=\LN(W_c[x[n];S_{t-1}[n]])$ and $X^{\mathrm{s}}[n]=\LN(W_{\mathrm{s}}\,x[n])$.
Every $W$ in this appendix is a linear map with a bias.
We use $\tau_{\mathrm{b}}=\tau_{\mathrm{a}}=\tau_{\mathrm{s}}=2$ and $V_{\mathrm{th}}=0.5$.
All compartments are cleared at the start of every environment step.
The cue therefore does not reach the next environment step, and \cref{eq:supp_reset} also resets the dendrites at firing, as analyzed in \cref*{sec:analysis}.

\paragraph{Recurrent LIF.}
The sequence model is one layer of 512 LIF neurons that follow \cref*{eq:lif,eq:lif_fire}, with $\tau=2$ and $V_{\mathrm{th}}=0.5$.
The input current is $X[n]=\LN(W[x[n];S_{t-1}[n]])$.
The state is cleared at the start of every environment step.

\paragraph{Spiking neurons with long memory.}
GRSN follows its paper~\cite{qin2025grsn}, and DH-SNN and TC-LIF follow their official code.
All three keep their state across environment steps and update once per environment step.
Here $x_t$ is the firing rate of the input spikes over the $T$ simulation steps, and $S_t$ is repeated for $T$ simulation steps to form $h_t$.
We add layer normalization to the candidate current of GRSN before its ReLU and to the branch inputs of DH-SNN.
Without it, the neurons do not fire in this world model.
All spiking baselines use the same surrogate gradient as PDN, given in Appendix~\ref{supp:pdn}.

GRSN~\cite{qin2025grsn} keeps its memory in a gated current $i_t$ and reads only $x_t$.
Its membrane potential $u_t$ updates with a soft reset:
\begin{align}
F_t &= \sigma(W_f x_t), \label{eq:supp_grsn}\\
i_t &= F_t\odot i_{t-1} + (1-F_t)\odot\mathrm{ReLU}(W_i x_t),\\
u_t &= \beta\odot\hat u_{t-1} + (1-\beta)\odot i_t,\\
S_t &= \Theta(u_t - V_{\mathrm{th}}), \qquad \hat u_t = u_t - V_{\mathrm{th}}S_t,
\end{align}
where $\beta$ is a learned parameter of each neuron and $V_{\mathrm{th}}=1$.
As in \cref*{sec:analysis}, $i_t$ decays by real factors, so an early strong input and a recent weak input can leave the same trace.

Each neuron of DH-SNN~\cite{zheng2024dhsnn} has 8 dendritic branches.
Each branch reads a fixed random eighth of the input $[x_t;S_{t-1}]$:
\begin{align}
i_{t,m} &= \beta_m\odot i_{t-1,m} + (1-\beta_m)\odot W_m[x_t;S_{t-1}], \label{eq:supp_dhsnn}\\
u_t &= \alpha\odot u_{t-1} + (1-\alpha)\odot\sum\nolimits_m i_{t,m} \nonumber\\
&\quad - V_{\mathrm{th}}S_{t-1},\\
S_t &= \Theta(u_t - V_{\mathrm{th}}),
\end{align}
where $V_{\mathrm{th}}=1$.
The factors $\beta_m$ and $\alpha$ are sigmoids of learned time constants.
These time constants are initialized from $\mathcal{U}(2,6)$ and $\mathcal{U}(0,4)$, respectively.
The write gain of each branch is $1-\beta_m$, so a longer retention means a weaker write.
This matches the analysis of \cref*{eq:bound} in \cref*{sec:analysis}.

TC-LIF~\cite{zhang2024tclif} updates a dendritic and a somatic compartment:
\begin{align}
v^{\mathrm{d}}_t &= v^{\mathrm{d}}_{t-1} - p\,v^{\mathrm{s}}_{t-1} + Wx_t + RS_{t-1}, \label{eq:supp_tclif}\\
v^{\mathrm{s}}_t &= v^{\mathrm{s}}_{t-1} + q\,v^{\mathrm{d}}_t,
\end{align}
where $p=\sigma(\beta_1)$ and $q=\sigma(\beta_2)$.
The two scalars $\beta_1$ and $\beta_2$ are learned, shared by the whole layer and initialized at 0.
The neuron fires with $S_t=\Theta(v^{\mathrm{s}}_t-V_{\mathrm{th}})$.
After firing, $v^{\mathrm{d}}$ drops by $\gamma S_t$ and $v^{\mathrm{s}}$ drops by $V_{\mathrm{th}}S_t$, with $\gamma=0.5$ and $V_{\mathrm{th}}=1$.
Without firing and input, the transition matrix of $(v^{\mathrm{d}},v^{\mathrm{s}})$ is
\begin{equation}
\begin{pmatrix}1 & -p\\ q & 1-pq\end{pmatrix}.
\label{eq:supp_tclif_matrix}
\end{equation}
Its determinant is 1 and its trace is $2-pq$, so its eigenvalues are $e^{\pm i\omega}$ with $\cos\omega=1-\tfrac12 pq$.
The two compartments therefore keep memory in an oscillation that does not decay.
The whole layer has one frequency, and the two shared scalars set the period $2\pi/\omega$.
The period starts at 12.4 steps.
After training, it is 11.7 to 13.1 steps across the 16 runs on BSuite, POPGym and the world model probes.
Intervals that differ by about a whole number of periods leave similar phases.
This is the case of a single frequency in \cref*{sec:analysis}.

\section{Implementation of PDN}
\label{supp:pdn}

\paragraph{Structure and settings.}
The sequence model stacks two PDN layers with $N=512$ neurons each.
The input $x_t$ of the first layer is the firing rate of the input spikes of the sequence model over $T=5$ simulation steps.
The second layer reads the firing rate of the first layer, and its spikes form $h_t$.
We call it the output layer below.
\Cref*{fig:dendrites} and the statistics in this appendix use the output layer.
In \cref*{fig:dendrites}, the stochastic state is set to its mode, and panel (b) omits the resonant channels with periods below 10 steps.
Each neuron has $M=2$ channels, one integrator channel and one resonant channel, and $V_{\mathrm{th}}=0.5$.
A resonant channel stores a real part and an imaginary part.
An integrator channel has $\theta$ fixed at 0, so its imaginary part stays 0.

At initialization, the retention times $\tau$ are uniform on a log scale between 1 and 1000 environment steps.
The phase increments $\theta$ of the resonant channels are uniform on $[0,2\pi)$, the full phase range of LRU~\cite{orvieto2023lru}.
Both are learned.
The real and imaginary parts of the readout weights $c_m$ are initialized from $\mathcal{N}(0,1/M)$.

\paragraph{Training.}
The step function of the soma is trained with a surrogate gradient~\cite{neftci2019surrogate,wu2018stbp}, the triangular form in~\cite{sun2025spikingwm}, $\max(0,\alpha-\alpha^2|x|)$.
Here $x$ is the input minus the corresponding threshold, and $\alpha=2$.
The gradient along the dendrite passes through $\partial d_t/\partial d_{t-1}=\lambda e^{i\theta}$, without the surrogate gradient.
The path through the spike feedback $\bar S_{t-1}\to R\to I_t$ does use the surrogate gradient.

\paragraph{Computation at inference.}
As in the spiking baselines of Appendix~\ref{supp:mcn}, the input current $I_t$ of \cref*{eq:layer} and the somatic potential $u_t$ of \cref*{eq:soma} pass through layer normalization~\cite{ba2016layernorm} before the write and the thresholds.
At inference $\lambda$ is fixed, so $g(\lambda)$ is a constant of each channel.
It can be merged in advance into the scale $\gamma$ and bias $\beta$ that the input layer normalization learns for each channel:
\begin{equation}
g(\lambda)\odot\big(\gamma\odot\hat v+\beta\big)=\gamma'\odot\hat v+\beta',
\label{eq:supp_merge}
\end{equation}
where $\hat v$ is the normalized input, $\gamma'=g(\lambda)\odot\gamma$ and $\beta'=g(\lambda)\odot\beta$.
NWG therefore adds no operations.
The factor $1/T$ of the firing rate can be merged into the synaptic weights in the same way.
The matrices $B$, $R$ and $D$ have no bias, so the synapses only accumulate spikes.

\paragraph{Training keeps the scale of NWG.}
The agent of \cref*{fig:dendrites} is trained on BSuite at 101 steps.
In this agent, the scale $\gamma$ learned by the input layer normalization does not depend on $\tau$.
The response energy $\gamma^2$ of the channels stays within 0.56 to 1.61, with a median of 1.0, so the scale set by NWG is kept.
Training does not make up for a leaky integration gain either.
We replace the gain with $1-\lambda$ and train on cue recall at 64 steps.
In this ablated model, $\gamma$ is again about 1 and does not depend on $\tau$.
The median response energy is 0.0018 for channels with $\tau>100$ and 0.048 for channels with $\tau\le100$, so channels with long retention times stay suppressed.
As shown in \cref*{tab:ablation}, this variant fails at 64 steps.

\paragraph{Effective rank.}
\Cref*{fig:effrank} writes the same unit input into every channel of the output layer.
By \cref*{eq:pdm}, the trace $r_k$ after $k$ steps holds the real parts of $g(\lambda)\lambda^k e^{ik\theta}$ in the 1024 channels and the imaginary parts in the 512 resonant channels.
This trace does not depend on the statistics of the input, and firing does not change it.
All channels count with equal weight, as when the readout weights do not scale with $\tau$.
The traces $r_1,\dots,r_K$ form a $K\times1536$ matrix.
Its singular values $\sigma_i$ are normalized as $p_i=\sigma_i/\sum_j\sigma_j$.
The effective rank is $\exp(-\sum_i p_i\log p_i)$~\cite{roy2007erank}.
It lies between 1 and $K$, and it equals $K$ when the $K$ traces are orthogonal and have the same norm.
The control without resonance sets $\theta$ to 0 in all channels, so all 1024 channels become integrator channels.
The control without NWG keeps $\tau$ and $\theta$ and only changes the write gain to $1-\lambda$.
The control without both makes both changes, which gives multiple time constants.
At $K=101$, the first layer gives effective ranks of 72.6, 3.4, 39.0 and 3.3 for PDN and the three controls.
These are almost the same as in the output layer.
We also replace the trained $\tau$ and $\theta$ with draws from their initialization.
There $\tau$ is uniform on a log scale between 1 and 1000, and $\theta$ of the 512 resonant channels is uniform on $[0,2\pi)$.
Four random draws give 71.2 to 74.2, 3.4, 38.7 to 40.6 and 3.2 to 3.3.
The differences therefore come from the structure itself.

\paragraph{Policy input from the dendrites.}
In RL, the policy and value networks also read the dendritic state of the output layer.
This state has 1536 values, the real parts of the 1024 channels and the imaginary parts of the 512 resonant channels.
These values are standardized to give $\hat d_t$.
At simulation step $n$, the ON frame and the OFF frame are, respectively,
\begin{equation}
\Theta\big(\hat d_t-(n-\tfrac12)\tfrac2T\big),\qquad
\Theta\big({-\hat d_t}-(n-\tfrac12)\tfrac2T\big).
\label{eq:supp_onoff}
\end{equation}
The two frames form $\tilde d_t$ in \cref*{eq:pdswm_policy}.
Each simulation step thus adds 3072 binary inputs to $(z_t,h_t)$.
They enter the first layer of the policy and value networks through a map of rank 64.

\section{Experimental setup}
\label{supp:setup}

\paragraph{Shared world model.}
All spiking models follow the paradigm of \cref*{sec:paradigm} and have the size of DreamerV3-S.
The world model has a 512-dimensional deterministic state, 32 categorical latents with 32 classes each, and 512 hidden units.
Every layer outside the sequence model consists of a linear map, layer normalization and LIF neurons.
These neurons use $\tau=2$, $V_{\mathrm{th}}=0.5$ and $T=5$ simulation steps per environment step, as in~\cite{sun2025spikingwm}.
\dv replaces the LIF neurons with SiLU, uses one simulation step and has a GRU core.
The training hyperparameters follow \dv.

\paragraph{Benchmarks.}
\Cref{tab:supp_bench} lists the settings of each benchmark.
On BSuite the training window covers the whole episode, which memory length requires~\cite{samsami2024r2i}.
The environment settings of POPGym come from the code of R2I.
The RepeatPrevious returns in \cref*{tab:rl} come from 512 episodes at the final checkpoint, with the same card order for every model.
Evaluation uses the mode of the policy.

\begin{table*}[t]
  \centering\tabfont
  \caption{\textbf{Benchmark settings.}}
  \label{tab:supp_bench}
  \begin{tabular}{@{}l c c c c c c@{}}
\toprule
Benchmark & Env.\ steps & Envs & Train ratio & Batch & Reward head & Evaluation \\
\midrule
BSuite $L$=8 / 16 / 32 / 64 & 150k / 200k / 300k / 500k & 4 & 64 & 16$\times$32 / 64 / 64 / 80 & by action & 32 episodes every 10k steps \\
BSuite $L$=51 / 71 / 101 & 1M & 4 & 64 & 16$\times$64 / 80 / 128 & by action & 32 episodes every 20k steps \\
POPGym RepeatPrevious & 2M & 8 & 64 & 16$\times$64 & \dv & 16 episodes every 50k steps \\
DMC walker walk, proprio.\ / pixels & 500k / 1M & 4 & 512 & 16$\times$64 & \dv & 10 episodes every 20k steps \\
Memory Maze probes & 1M updates & -- & -- & 32$\times$48 & symlog MSE & -- \\
\bottomrule
\end{tabular}

\end{table*}

\paragraph{R2I.}
The BSuite results are read from the median learning curves in appendix Figure 7 of \cite{samsami2024r2i}.
There R2I uses the default reward head of \dv, and its memory steps are one fewer than our $L$.
On POPGym, we run R2I with its official configuration and a budget of 2M steps.
The training return of R2I stays at chance throughout the 2M steps.
On Memory Maze and walker walk, the layers of R2I have the same widths as the other models.
The walker walk return is the mean over the last 60 training episodes.

\paragraph{Parameter counts.}
On BSuite, the world model of \method has 8.4M parameters, \dv has 7.4M and \swm has 7.1M.
Recurrent LIF, GRSN, DH-SNN and TC-LIF have 6.3M.
In this order, the sequence models have 2.6M, 1.6M, 1.3M and 0.5M parameters.
For DH-SNN we count only the synapses that its branches actually connect.
The policy and value networks have 3.4M parameters in the baselines and 4.1M in \method.
The extra parameters read the ON/OFF encoding of the dendritic state.
Appendix~\ref{supp:policy} gives a control of the same size as the baselines.

\paragraph{Size and memory.}
Comparisons at the same size show that memory comes from the design.
The variants in \cref*{tab:ablation} and Appendix~\ref{supp:probe} keep the world model at 8.4M.
Removing any one design, or starting all retention times at 16 steps, makes at least one probe fail.
Recurrent LIF, GRSN, DH-SNN and TC-LIF have the same size, and their return at 32 steps on BSuite ranges from 0.06 to 1.00.
On the three probes of \cref*{tab:ablation}, removing the spike feedback $R$ reduces the world model to 7.4M, the size of \dv.
The AUCs are then 1.00, 1.00 and 0.94, and those of \dv are 1.00, 0.50 and 0.50.
With $M=4$ channels, the world model grows to 10.5M, and the AUCs are 1.00, 1.00 and 0.93.
\Cref*{tab:size} gives the control with widened baselines.

\begin{table}[t]
  \centering\tabfont
  \caption{\textbf{Steps and returns on BSuite.}
  The upper part gives how many of three seeds reach an evaluation return of 0.9 within the budget.
  The middle part gives the environment steps until the evaluation return first reaches 0.9, and -- means that fewer than two seeds reach it.
  The lower part gives the final return, the mean of the last three evaluations.
  The middle and lower parts give the median of three seeds, and for R2I the median learning curve of its 10 runs.
  $^\dagger$Lengths and budget of R2I.}
  \label{tab:supp_bsuite}
  \setlength{\tabcolsep}{2.8pt}
\begin{tabular}{@{}l ccccccc@{}}
\toprule
Method & $L$=8 & 16 & 32 & 64 & 51$^\dagger$ & 71$^\dagger$ & 101$^\dagger$ \\
\midrule
\multicolumn{8}{c}{Seeds that reach 0.9} \\
\midrule
\dv (ANN) & 3 & 3 & 3 & 0 & 2 & 0 & 0 \\
\midrule
\swm & 0 & 0 & 1 & 0 & 0 & 0 & 0 \\
Recurrent LIF & 3 & 0 & 0 & 0 & 1 & 0 & 0 \\
GRSN & 3 & 3 & 0 & 0 & 0 & 0 & 0 \\
DH-SNN & 3 & 3 & 2 & 0 & 0 & 0 & 0 \\
TC-LIF & 3 & 3 & 3 & 2 & 3 & 1 & 3 \\
\oursrow \oursfirst{l}{\textbf{\method (ours)}} & 3 & 3 & 3 & 3 & 3 & 2 & \ourslast{2} \\
\oursbelow
\multicolumn{8}{c}{Environment steps until the return first reaches 0.9} \\
\midrule
\dv (ANN) & \textbf{12k} & 22k & 92k & -- & 902k & -- & -- \\
R2I (ANN) & \multicolumn{4}{c}{not reported} & 790k & 520k & -- \\
\midrule
\swm & -- & -- & -- & -- & -- & -- & -- \\
Recurrent LIF & 132k & -- & -- & -- & -- & -- & -- \\
GRSN & 22k & 122k & -- & -- & -- & -- & -- \\
DH-SNN & 32k & 92k & 192k & -- & -- & -- & -- \\
TC-LIF & \textbf{12k} & 22k & \textbf{22k} & 142k & 102k & -- & \textbf{242k} \\
\oursrow \oursfirst{l}{\textbf{\method (ours)}} & \textbf{12k} & \textbf{12k} & \textbf{22k} & \textbf{102k} & \textbf{62k} & \textbf{242k} & \ourslast{\textbf{242k}} \\
\oursbelow
\multicolumn{8}{c}{Final return} \\
\midrule
\dv (ANN) & \textbf{1.00} & 0.98 & \textbf{1.00} & 0.04 & \textbf{0.98} & 0.04 & 0.04 \\
R2I (ANN) & \multicolumn{4}{c}{not reported} & 0.93 & \textbf{0.89} & 0.32 \\
\midrule
\swm & $-$0.06 & $-$0.02 & 0.06 & $-$0.04 & 0.02 & 0.02 & $-$0.06 \\
Recurrent LIF & \textbf{1.00} & $-$0.02 & 0.06 & 0.04 & $-$0.04 & 0.02 & 0.02 \\
GRSN & \textbf{1.00} & 0.98 & 0.06 & $-$0.02 & 0.04 & 0.08 & $-$0.02 \\
DH-SNN & 0.96 & 0.98 & 0.88 & 0.02 & 0.02 & 0.04 & 0.02 \\
TC-LIF & \textbf{1.00} & \textbf{1.00} & \textbf{1.00} & 0.88 & 0.92 & 0.10 & 0.92 \\
\oursrow \oursfirst{l}{\textbf{\method (ours)}} & 0.98 & \textbf{1.00} & 0.98 & \textbf{0.98} & 0.92 & 0.69 & \ourslast{\textbf{0.94}} \\
\oursbottom
\end{tabular}

\end{table}

\section{Rewards that depend on cue and action}
\label{supp:reward}

The terminal reward of BSuite memory length is $+1$ if the action equals the cue and $-1$ otherwise.
It is the exclusive or of the remembered value and the action.
Neither the cue nor the action alone correlates with the reward, so a scalar reward head that reads $(h_t,z_t)$ receives no first-order learning signal.
At $L=4$, a fully trained ANN world model encodes both the cue and the action in $h_t$, with a linear decoding accuracy of at least 0.94.
Its reward AUC still stays near 0.5, so the obstacle is the reward head.
We therefore let the reward head output one value per action and take the value of the executed action, trained with a symlog MSE loss.
The reward then becomes a linear function of the remembered cue.
All models that we run on BSuite use this reward head.
\Cref{tab:supp_bench} gives the reward heads of the other benchmarks.

\section{World model probes}
\label{supp:probe}

The probes remove exploration and credit assignment and measure only the memory of the world model.
This appendix gives their protocol.
It then supports the results of \cref*{sec:verify,sec:ablation} with the learning speed and the retention time.

\begin{table*}[t]
  \centering\tabfont
  \caption{\textbf{Updates until the reward AUC of the world model probes reaches 0.9.}
  -- means a final AUC below 0.9, given in parentheses.
  $^\ast$Held out.}
  \label{tab:supp_probe}
  \begin{tabular}{@{}l cccc ccc@{}}
\toprule
 & \multicolumn{4}{c}{Cue recall} & \multicolumn{3}{c}{RepeatPrevious} \\
\cmidrule(lr){2-5}\cmidrule(l){6-8}
Method & $L$=8 & 16 & 32 & 64 & $k$=4 & 32 & 64$^\ast$ \\
\midrule
\dv (ANN) & \textbf{0.5k} & 1k & 6k & -- (0.50) & \textbf{3k} & -- (0.50) & -- (0.50) \\
\midrule
\swm & -- (0.49) & -- (0.54) & -- (0.66) & -- (0.52) & 5k & -- (0.50) & -- (0.50) \\
Recurrent LIF & 6k & -- (0.52) & -- (0.50) & -- (0.50) & 4k & -- (0.50) & -- (0.50) \\
GRSN & 1.5k & 4k & -- (0.51) & -- (0.51) & -- (0.89) & -- (0.51) & -- (0.50) \\
DH-SNN & 1.5k & 2k & 4.5k & -- (0.52) & -- (0.63) & -- (0.50) & -- (0.50) \\
TC-LIF & \textbf{0.5k} & \textbf{0.5k} & \textbf{1k} & \textbf{3.5k} & -- (0.86) & -- (0.50) & -- (0.57) \\
\oursabove
\oursrow \oursfirst{l}{\textbf{\method (ours)}} & \textbf{0.5k} & \textbf{0.5k} & \textbf{1k} & 5.5k & \textbf{3k} & \textbf{8k} & \ourslast{\textbf{8k}} \\
\oursbottom
\end{tabular}

\end{table*}

\paragraph{Cue recall.}
A uniform random policy collects the episodes of BSuite memory length.
The training set has 200k steps and the evaluation set has 512 episodes.
All models use the same data.
The terminal reward is replaced by the cue itself ($\pm1$).
It does not depend on the action, so a world model with memory can predict it linearly.
The world model trains for 12k updates on batches of 16 sequences that cover the whole episode, with a symlog MSE reward head.
Every 500 updates, we run the world model on the evaluation episodes from their start.
We then compute the AUC of the reward prediction at the recall step between positive and negative cues.

\paragraph{RepeatPrevious.}
Episodes come from POPGym RepeatPrevious with random actions.
The reward says whether the action names the suit of the card from $k$ steps back, with unit values $\pm1$.
The world model trains for 10k updates with batches of 16$\times$64.
The reward head outputs one value per action, as in Appendix~\ref{supp:reward}.
The AUC is computed over all steps of the evaluation episodes.
Hard ($k=64$) is held out as a test and trains for 20k updates with a training window of 128.
\Cref*{tab:probe} reports the mean of the last three evaluations of each probe.

\paragraph{Learning speed.}
\Cref{tab:supp_probe} gives the updates that each model needs to reach an AUC of 0.9.
DH-SNN and TC-LIF learn cue recall at 32 and 64 steps, respectively.
Yet both have an AUC of only 0.50 at $k=32$.
\method needs 8k updates for $k=32$ and also 8k for the test at $k=64$, so doubling the memory length adds no updates.
Recalling a cue and telling when an input occurred are therefore two abilities, and only \method has both.

\paragraph{Ablation of the retention time.}
How long a task needs to remember is unknown in advance, so the retention times of PDM span 1 to 1000 steps.
When all channels start with a retention time of 16 steps, the AUC of cue recall stays at 1.00 at 32 steps and falls to 0.49 at 64 steps.
When all channels start at 128 steps, it is 1.00 at both lengths.
A single retention time must cover the task length.
A spectrum of retention times frees PDM from tuning for each task.

\section{Details of the causal interventions}
\label{supp:interv}

\Cref*{sec:verify} shows that once multicompartment neurons keep their state across environment steps, the cue stays in the membrane potential but cannot drive spikes.
This appendix gives the implementation and the step by step results of the interventions.
Decoding curves, thresholds and firing rates then confirm that this limit comes from the write gain.

\begin{figure}[t]
  \centering
  \includegraphics[width=\linewidth]{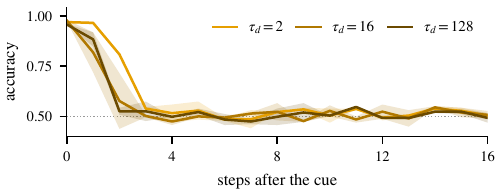}
  \caption{\textbf{Decoding curves of the cue with both resets.}
  The multicompartment neuron on the cue recall probe at $L=16$, decoding the cue from spikes at three dendritic time constants.
  Lines give the mean of two runs and bands their range, and the dotted line marks chance.}
  \label{fig:supp_cue}
\end{figure}

\paragraph{Implementation.}
All three interventions act on the multicompartment neuron of Appendix~\ref{supp:mcn}.
The two dendrites share one time constant, written $\tau_d$.
State retention removes the clearing at the start of each environment step, so the compartments are cleared only at the start of an episode.
No dendritic reset sets $V^c[n]=H^c[n]$ for $c\in\{\mathrm{b},\mathrm{a}\}$, and the soma still resets with $V^{\mathrm{s}}[n]=H^{\mathrm{s}}[n](1-S[n])$.
Gain normalization multiplies the dendritic input $X^c[n]$ by $\sqrt{\tau_d/2}$, which gives dendrites with different $\tau_d$ the same stationary amplitude.
The other two interventions need state retention.
Without it, a dendritic time constant of 16, no dendritic reset alone and gain normalization alone all fail to reach an AUC of 0.9 at 8 or 16 steps.

\begin{table}[t]
  \centering\tabfont
  \caption{\textbf{Three interventions on the multicompartment neuron.}
  Thousands of updates until the reward AUC exceeds 0.9 on the cue recall probe, for two runs, where lower is faster.
  -- means a final AUC below 0.9 after 12k updates.
  $\tau_d$ is the dendritic time constant.}
  \label{tab:interventions}
  \setlength{\tabcolsep}{2.2pt}
\begin{tabular}{@{}ccc c ccc@{}}
\toprule
\makecell{State\\evolution} & \makecell{Spike\\readout} & \makecell{State\\evolution} & & & & \\
\cmidrule(lr){1-1}\cmidrule(lr){2-2}\cmidrule(lr){3-3}
\makecell{State\\retention} & \makecell{No dend.\\reset} & \makecell{Gain\\norm.} & $\tau_d$ & $L$=8 & 16 & 32 \\
\midrule
 & & & 2 & -- / -- & -- / -- & -- / -- \\
 & & & 128 & -- / -- & -- / -- & -- / --  \\
\cmark & & & 2 & -- / 9 & -- / -- & -- / --  \\
\cmark & & & 128 & 3 / 4 & 8 / 8.5 & -- / --  \\
\cmark & \cmark & & 128 & 3 / 3 & 4.5 / 4.5 & -- / -- \\
\cmark & \cmark & \cmark & 128 & \textbf{0.5 / 0.5} & \textbf{0.5 / 0.5} & \textbf{2 / 3} \\
\bottomrule
\end{tabular}

\end{table}

\paragraph{Step by step results.}
As shown in \cref{tab:interventions}, with both the clearing at every step and the dendritic reset in place, the neuron cannot remember 8 steps even with a dendritic time constant of 128.
State retention lets the world model remember 16 steps, and removing the dendritic reset nearly halves the updates needed to learn 16 steps.
At this point, 32 steps still fail.
With gain normalization, the two runs learn 32 steps in 2k and 3k updates, faster than the 6k of \dv in Appendix~\ref{supp:probe}.
After the three interventions, the soma still resets at firing, and the final AUC at 64 steps is only 0.51.

\begin{figure}[t]
  \centering
  \includegraphics[width=\linewidth]{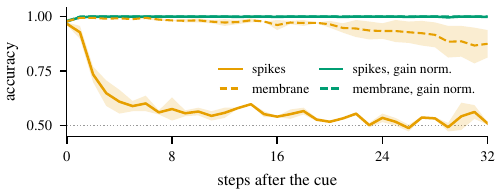}
  \caption{\textbf{The cue stays in the membrane potential but cannot drive firing.}
  Linear decoding of the cue from spikes and membrane potentials on the cue recall probe at $L=32$ with $\tau_d=128$, state retention and no dendritic reset.
  Lines give the mean of two runs and bands their range, and the dotted line marks chance.}
  \label{fig:scale}
\end{figure}

\paragraph{The cue stays in the membrane potential.}
A linear decoder reads the cue from spikes and membrane potentials in the world model probes.
As shown in \cref{fig:supp_cue}, with both resets the cue can be decoded from the spikes for only 2 to 3 steps at all three dendritic time constants.
A longer time constant therefore does not extend memory.
\Cref{fig:scale} applies state retention and no dendritic reset at 32 steps.
The membrane potentials then keep the cue over the whole episode, with a decoding accuracy of 0.88 at the recall step.
The spikes fall to about 0.6 within 5 steps and reach only 0.51 at the recall step.
At $\tau_d=128$, the amplitude of the cue in the dendrites is 0.004 to 0.009, about 1\% of the threshold 0.5.
This amplitude is the root mean square of the difference between the mean membrane potentials under the two cues.
With gain normalization, the decoding accuracy of both spikes and membrane potentials stays near 1.0 throughout the 32 steps, and the world model learns this length.

\paragraph{Thresholds and firing rates.}
If the firing reset limited memory through the firing frequency, a lower threshold and more firing should shorten memory.
As shown in \cref{tab:supp_threshold}, every condition at 16 steps is slowest or fails at threshold 1.0, and all conditions learn at threshold 0.25.
A lower threshold lets the trace of about 1\% reach the spikes.
With the three interventions, the threshold only changes the updates from 0.5k to 1k.
We also cap the firing rate under the three interventions at 0.06.
This is below the 0.08 to 0.09 of state retention with no dendritic reset, and 32 steps are still learned in 2k updates.
At these lengths, the limit on the memory of the multicompartment neuron is therefore the write gain, that is, the weak distant traces of \cref*{sec:analysis}.

\begin{table}[t]
  \centering\tabfont
  \caption{\textbf{Effect of the threshold on cue recall at 16 steps.}
  Updates until the reward AUC reaches 0.9 at $\tau_d=128$.
  -- means not reached within 12k updates.}
  \label{tab:supp_threshold}
  \begin{tabular}{@{}l ccc@{}}
\toprule
Condition & Threshold 0.25 & 0.5 & 1.0 \\
\midrule
State retention & 8.5k & 8k to 8.5k & -- \\
State retention, no dendritic reset & 2.5k & 4.5k & -- \\
State retention, gain normalization & 2k & 5k & 5.5k \\
Three interventions & \textbf{0.5k} & \textbf{0.5k} & \textbf{1k} \\
\bottomrule
\end{tabular}

\end{table}

\section{Policy input}
\label{supp:policy}

The policy and value networks of \method also read the ON/OFF encoding of the dendritic state.
This encoding carries finer timing information than the spike counts of $h_t$.
This appendix compares a policy that reads only $(z_t,h_t)$.
The comparison tests whether the advantage of \method comes from the state of the world model or from this reading path.

\begin{table}[t]
  \centering\tabfont
  \caption{\textbf{Policy input of \method.}
  Both policies use the same world model.
  Params counts the policy and value networks.
  The BSuite rows give the environment steps until the return first reaches 0.9.
  Each cell is one run, seed 0 except seed 1 for \method at 101 steps.}
  \label{tab:supp_policy}
  \begin{tabular}{@{}l >{\columncolor{oursblue}}c c@{}}
\toprule
 & \multicolumn{2}{c}{Policy input} \\
\cmidrule(l){2-3}
 & \multicolumn{1}{c}{\begin{tabular}[b]{@{}c@{}}$(z_t,h_t)$ and ON/OFF\\ encoding (\method)\end{tabular}} & $(z_t,h_t)$ only \\
\oursabove
Params\oursstrut & 4.1M & 3.4M \\
\oursmidrule
\multicolumn{3}{c}{\oursstrut BSuite: environment steps to 0.9} \\
\oursmidrule
$L$=8\ourstopstrut & \textbf{12k} & \textbf{12k} \\
16 & \textbf{12k} & \textbf{12k} \\
32 & \textbf{22k} & \textbf{22k} \\
64 & \textbf{82k} & 92k \\
71 & \textbf{182k} & 202k \\
101\oursbotstrut & \textbf{142k} & 162k \\
\oursmidrule
\multicolumn{3}{c}{\oursstrut RepeatPrevious: return} \\
\oursmidrule
Easy\ourstopstrut & \textbf{0.68} & 0.51 \\
Medium\oursbotstrut & \textbf{0.45} & 0.22 \\
\oursbottom
\end{tabular}

\end{table}

The two policies in \cref{tab:supp_policy} share one world model.
The policy and value networks that read only $(z_t,h_t)$ have the size of the baselines.
On BSuite, this policy also learns all lengths in the table at a similar speed, so the spike counts of $h_t$ can carry one cue.
On RepeatPrevious Medium its return is 0.22, above all baselines in \cref*{tab:rl}.
The advantage of \method therefore comes from the state of the world model.
Reading the dendrites further raises the return on tasks that need precise timing, from 0.51 to 0.68 on Easy and from 0.22 to 0.45 on Medium.

\section{Open-loop prediction}
\label{supp:diag}

The policy learns in imagination, so the world model has to keep predicting without new observations.
This appendix compares the frames that each world model predicts from the actions alone.

Each world model trains on walker walk from pixels for 1M steps.
We take 8 segments from one evaluation episode of \method.
Each world model observes 5 frames of a segment and then predicts 45 frames from the actions alone.
As shown in \cref*{fig:walker}, \method has the lowest error over longer horizons.
The state of \method thus keeps advancing the motion without new observations.

\section{Memory Maze}
\label{supp:mm}

After a target object leaves the view, the current image no longer gives its position.
Locating it then depends on the history kept in the state.
This appendix gives the probe setup, measures this history with a memoryless probe and shows how long each model keeps the position of an object that has left the view.

\begin{figure*}[t]
  \centering
  \includegraphics[width=\textwidth]{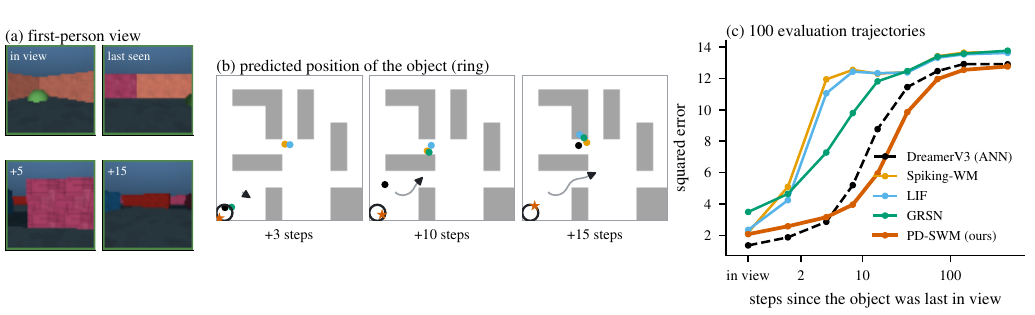}
  \caption{\textbf{Memory of objects out of view.}
  The Memory Maze probes of \cref*{tab:rl}.
  (a) First-person views from evaluation trajectory 0, where an object stays in view for 5 steps and then leaves it for at least 40 steps.
  (b) Object positions predicted by each model 3, 10 and 15 steps after the object left the view.
  The ring is the true position, the star is \method, the arrow is the agent, and the grey line is its path since then.
  (c) Squared error of the predicted object position against the steps since the object left the view, over the first 100 evaluation trajectories.}
  \label{fig:mmaze}
\end{figure*}

\paragraph{Setup.}
We use the official offline dataset and scoring of Memory Maze 9$\times$9~\cite{pasukonis2023memorymaze}.
The training set has 29k episodes and the evaluation set has 1000 episodes, each with 1000 steps.
The world model trains for 1M updates with truncated backpropagation through time and batches of 32$\times$48.
The state carries over between consecutive segments.
The probes are MLPs with 4 layers of 1024 units.
They train alongside the world model on the same batches, and their gradients do not reach the world model.
They read the policy input and the agent pose.
They predict the positions of the target objects relative to the agent and the 9$\times$9 wall layout.
The policy input of \method includes the ON/OFF encoding of the dendrites from Appendix~\ref{supp:pdn}.
We report the mean over the last 500 steps of the evaluation episodes.
A constant predictor reaches an object MSE of 24.0 and a wall accuracy of 80.8\%.
In \cref{fig:mmaze}, an object counts as in view when it lies inside the $90^\circ$ field of view and no wall blocks the line of sight.

\paragraph{Memoryless probe.}
A second set of probes reads only the embedding of the current image and also receives the agent pose.
The error that the state probe removes relative to this probe measures the history held in the state.
As shown in \cref{tab:supp_mm}, this difference is $-0.3$ to 0.5 for the spiking baselines, 2.0 for \dv, 2.9 for \method and 8.2 for R2I.

\begin{table}[t]
  \centering\tabfont
  \caption{\textbf{Object MSE on Memory Maze 9$\times$9.}
  After 1M updates, lower is better.}
  \label{tab:supp_mm}
  \begin{tabular}{@{}l cc@{}}
\toprule
Method & State probe & Memoryless probe \\
\midrule
\dv (ANN) & 9.8 & \textbf{11.8} \\
R2I (ANN) & \textbf{3.6} & \textbf{11.8} \\
\midrule
\swm & 11.8 & 12.0 \\
Recurrent LIF & 11.7 & 12.0 \\
GRSN & 11.5 & 12.0 \\
DH-SNN & 11.9 & 12.1 \\
TC-LIF & 12.3 & 12.0 \\
\oursabove
\oursrow \oursfirst{l}{\textbf{\method (ours)}} & 9.0 & \ourslast{11.9} \\
\oursbottom
\end{tabular}

\end{table}

\section{Operations and energy}
\label{supp:energy}

\begin{table}[t]
  \centering\tabfont
  \caption{\textbf{Parameters, operations and total energy per environment step.}
  RL agents on BSuite at $L=32$.}
  \label{tab:supp_energy}
  \setlength{\tabcolsep}{3pt}
\begin{tabular}{@{}l ccccc@{}}
\toprule
Method & \makecell{World model\\params} & \makecell{Policy\\params} & \makecell{SOP\\(M)} & \makecell{FLOPs\\(M)} & \makecell{Energy\\($\mu$J)} \\
\midrule
\dv (ANN) & 7.4M & 1.1M & 0.00 & 4.80 & 22.1 \\
R2I (ANN) & 17.2M & 1.2M & 0.00 & 9.61 & 44.2 \\
\midrule
\swm & 7.1M & 1.1M & 2.18 & 0.32 & \textbf{3.4} \\
\oursabove
\oursrow \oursfirst{l}{\textbf{\method (ours)}} & 8.4M & 1.3M & 3.64 & 0.32 & \ourslast{4.7} \\
\oursbottom
\end{tabular}

\end{table}

PDN adds dendritic channels, and the policy also reads the ON/OFF encoding of the dendritic state.
This appendix estimates the operations and energy of these designs with the formulas of \cite{zhou2024qkformer}.
The number of synaptic operations of layer $l$ depends on its firing rate $fr^l$, the number of simulation steps $T$ and the operations of the layer:
\begin{equation}
\mathrm{SOP}^l = fr^l \times T \times \mathrm{FLOPs}^l.
\label{eq:supp_sop}
\end{equation}
The energy of an SNN and of an ANN are
\begin{align}
E_{\mathrm{SNN}} &= E_{AC}\sum\nolimits_l \mathrm{SOP}^l + E_{MAC}\,\mathrm{FLOPs}_{\mathrm{real}}, \label{eq:supp_esnn}\\
E_{\mathrm{ANN}} &= E_{MAC}\,\mathrm{FLOPs}, \label{eq:supp_eann}
\end{align}
where $\mathrm{FLOPs}_{\mathrm{real}}$ counts the operations of linear layers with continuous inputs, of normalization and of the state updates inside neurons.
At 45 nm and 32 bits, $E_{AC}=0.9$ pJ and $E_{MAC}=4.6$ pJ~\cite{horowitz2014energy}.
We count the world model filter and the policy network that the agent runs at every step, averaged over evaluation episodes.
The filter consists of the encoder and the posterior update.
Memory access depends on the hardware and is not counted.
The policy of \method reads this encoding through a map of rank 64.
This map counts as SOP.
The first layer reads its 64 continuous outputs and counts as FLOPs.
R2I uses the BSuite configuration of its official code.
Its FLOPs cover one environment step, and a complex operation counts as two real ones.

\Cref{tab:supp_energy} compares \method on BSuite at $L=32$ with \swm and with the ANN world models \dv and R2I.
\method, \swm and \dv have the size of DreamerV3-S, with world models of 7.1M to 8.4M parameters.
\method uses 4.7~$\mu$J per environment step, about one fifth of \dv and one tenth of R2I.
\swm uses 3.4~$\mu$J.
The difference comes from more synaptic operations in the filter of \method and from the ON/OFF encoding that the policy reads.
\method spends about 1.3~$\mu$J more to gain long-term memory.

\end{document}